%% file: main.tex
\documentclass[10pt,twocolumn,letterpaper]{article}

\usepackage[pagenumbers]{cvpr}   

\usepackage{amssymb}
\usepackage{adjustbox}
\usepackage{multirow}
\usepackage{stfloats}
\usepackage{caption}

\definecolor{cvprblue}{rgb}{0.21,0.49,0.74}
\usepackage[pagebackref,breaklinks,colorlinks,allcolors=cvprblue]{hyperref}

\def\confName{CVPR}
\def\confYear{2027}

\title{\textsc{SpotCap}: Unified End-to-End Event Spotting and Captioning for Tennis Videos}

\author{Antoine Brimont \qquad Titus Zaharia\\
SAMOVAR, T\'el\'ecom SudParis, Institut Polytechnique de Paris\\
91120 Palaiseau, France\\
{\tt\small antoine.brimont@telecom-sudparis.eu}
}

\begin{document}

\twocolumn[{%
\renewcommand\twocolumn[1][]{#1}%
\maketitle
\begin{center}
  \centering
  \captionsetup{type=figure}
  \includegraphics[width=0.73\textwidth]{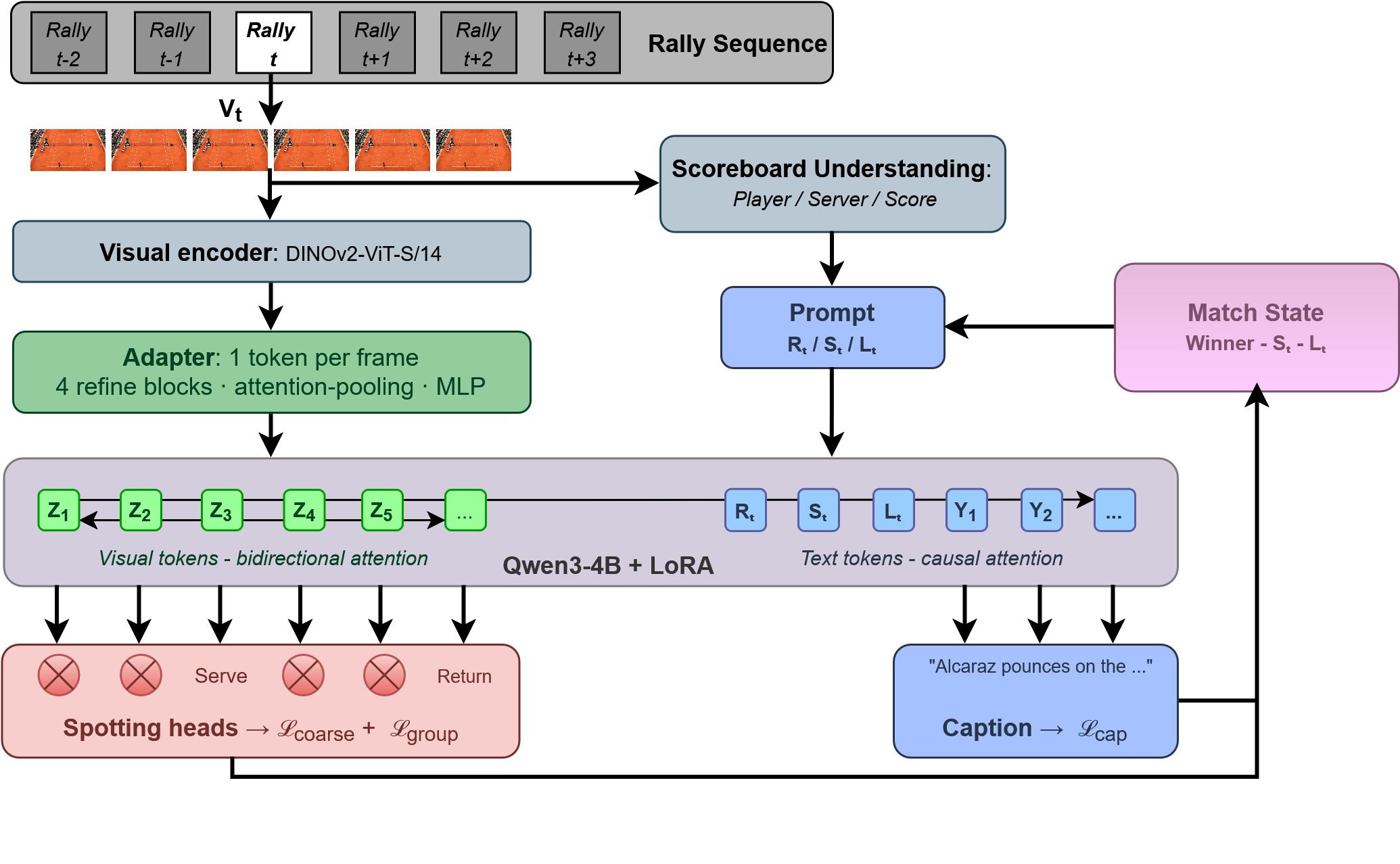}
  \captionof{figure}{Overview of \textsc{SpotCap}. Each frame $i$ of rally $t$ is
  encoded by a DINOv2 backbone and compressed by the adapter into a single visual token $z_i$. A single LLM processes visual tokens with bidirectional attention and text tokens causally, generating the caption tokens $y_j$. Spotting heads on the visual hidden states predict whether an event occurs ($\mathcal{L}_{\text{coarse}}$) and its attributes ($\mathcal{L}_{\text{group}}$). The predicted point winner is inserted into the prompt $R_t$ of the current rally, while generated captions and accumulated match statistics feed the memory ($S_{t+1}$, $L_{t+1}$) of the following points.}
  \label{fig:spotcap_architecture}
\end{center}%
\vspace{0.5em}
}]

\input{sec/0_abstract}
\input{sec/1_intro}
\input{sec/2_relatedwork}

\input{sec/3_SpotCap}
\input{sec/4_Experiment}
\input{sec/5_ccl}

{
    \small
    \bibliographystyle{ieeenat_fullname}
    \bibliography{main}
}

\end{document}

%% file: sec/0_abstract.tex
\begin{abstract} Automatically analyzing broadcast tennis requires both the precise localization of fast events and the generation of rich natural-language commentary. Precise Event Spotting (PES) models capture high-frame-rate dynamics but are restricted to a fixed set of classes, whereas Video-LLMs produce fluent descriptions but operate at low frame rates. Recent tennis-specific methods combine the two through decoupled pipelines, in which an external spotter serializes detected events into text for a Video-LLM. We introduce \textsc{SpotCap}, to our knowledge the first single model that jointly performs frame-level event spotting and rally-level captioning from native high-frame-rate video. \textsc{SpotCap} compresses each frame into a single visual token, applies bidirectional attention across visual tokens within a causal language decoder, and supervises each visual token with spotting objectives alongside the captioning loss. We further show that spotting annotations can be converted into question-answering pairs for pre-training. For spotting, \textsc{SpotCap} almost matches the dedicated TennisExpert spotter in event detection on independently annotated rallies, while remaining behind on fine-grained attributes. Moreover, the spotting supervision structures its visual representations by event type, which improves captioning. For captioning, \textsc{SpotCap} outperforms the memory-free TennisExpert pipeline and remains competitive with its full version, while using a single 4.2B-parameter model, a $14\times$ shorter input context and roughly half the inference memory.
\end{abstract}

%% file: sec/1_intro.tex
\section{Introduction} 
\label{sec:intro} 

Tennis ranks among the most widely broadcast sports worldwide. Its standardized broadcasts, with canonical camera angles, distinct ball-impact sounds and clear scoreboard overlays, make it well suited for automated video analysis, supporting match statistics, performance analytics, automated coaching and real-time commentary generation. 

In sports, identifying the exact timestamp and semantic category of an action is formalized as Precise Event Spotting (PES)~\cite{hong2022spotting}. Existing methods perform well using either skeleton-based representations~\cite{chen2021channel, liu2020disentangling, duan2022revisiting} or end-to-end architectures combining a visual backbone with a temporal head~\cite{hong2022spotting, xarles2024tdeed, liu2025f3set}. However, being formulated around a finite set of classes, they cannot produce detailed, contextual descriptions of the play.  

Generalist Video Large Language Models (Video-LLMs) have become strong baselines across diverse visual tasks, but remain ill-suited for fine-grained temporal understanding. They typically sample 1 to 2 frames per second and encode each frame into hundreds of visual tokens~\cite{zhang2025llavavideo, bai2025qwen3vl, wang2025internvl35}, which becomes intractable at the 25 to 60\,fps needed to follow fast actions: the resulting token explosion saturates the context and memory, forcing a trade-off between temporal resolution and contextual capacity.

TennisExpert~\cite{liu2026tennisexpert} addresses this in tennis with a decoupled pipeline: an independent PES model processes high-frame-rate video and serializes the detected events into text for a Video-LLM. This strategy bypasses the context-length barrier, but requires training and deploying separate models, inflates the decoder input with lengthy event descriptions ($\sim$14k tokens per rally), and introduces a semantic bottleneck: visual cues outside the predefined event vocabulary are discarded. In addition, the event annotations released with TennisVL are produced by this PES model, which was trained on F$^3$Set rallies that partly overlap TennisVL. We therefore compare against it on test rallies labeled independently.

We present \textsc{SpotCap} \footnote{Code available at \url{https://github.com/ABrimont/SpotCap}.}, a unified model that jointly performs event spotting and rally-level captioning. \textsc{SpotCap} ingests native high-frame-rate video and avoids token explosion by compressing each frame into a single visual token. Visual tokens attend to each other bidirectionally before text decoding, and the network is jointly optimized with spotting, attribute-classification and captioning losses. Our contributions are: \begin{itemize}  
\item \textsc{SpotCap}, to the best of our knowledge the first single   model that jointly performs frame-level event spotting, with fine-grained attributes, and rally-level captioning from native high-frame-rate video, using one token per frame and bidirectional attention over visual tokens. Applied in sliding windows, its spotting heads also segment full broadcasts into rallies without retraining, enabling end-to-end match commentary. 
\item Spotting supervision applied directly to the LLM's visual tokens, which structures the visual representations and improves captioning, and a pre-training stage, based on Q\&A pairs built from spotting annotations, that improves both tasks.   
\item Partially revised TennisVL event annotations from human F$^3$Set labels and audio-timed Match Charting Project records, used for training and for an evaluation independent of the TennisExpert spotter.
\item Event detection close to that of the dedicated TennisExpert spotter on these rallies, and captioning on par with TennisExpert, with a single 4.2B-parameter model and a 14$\times$ shorter input context.
\end{itemize}

%% file: sec/2_relatedwork.tex
\section{Related work} 
\label{sec:relatedwork} 

\textsc{SpotCap} lies at the intersection of three lines of work. Generalist Video-LLMs describe videos but rarely reason at the frame level, precise event spotting localizes fast actions without producing language, and existing sports captioning systems chain separate models.

\subsection{Generalist Video-LLMs} 
Generalist video-LLMs~\cite{bai2025qwen3vl, wang2025internvl35, zhang2025llavavideo} combine a visual encoder, an adapter mapping visual features into the textual space, and an LLM decoder, and perform well on video question answering, captioning and retrieval. To capture spatial detail, they allocate hundreds of tokens per frame and sample videos sparsely. Even with adaptive token budgets, processing hundreds of frames per clip remains prohibitive. Most also keep a causal attention mask over visual tokens, inherited from language pre-training. For event spotting, however, bidirectional attention across frames is essential: classifying and localizing a fleeting event often depends on what happens a few frames later. Prefix-LM architectures such as PaliGemma~\cite{beyer2024paligemma} and bidirectional models such as VidLaDA~\cite{pmlr-v306-he26c} relax this constraint, but bidirectional modeling across dense frame sequences remains largely unexplored.  

\subsection{Precise Event Spotting} 
PES is central to sports analytics, where fast and repetitive actions call for frame-level localization. Benchmarks span figure skating and gymnastics~\cite{hong2022spotting, shao2020finegym}, soccer~\cite{giancola2018soccernet, deliege2021soccernet} and badminton~\cite{wang2023shuttleset}. For tennis, F$^3$Set~\cite{liu2025f3set} provides frame-accurate human annotations of broadcast shots with over 1,000 fine-grained event types. Methods follow two paradigms: skeleton-based graph networks~\cite{liu2020disentangling, shi2020skeleton, chen2021channel, duan2022revisiting, zhou2024blockgcn, liu2025protogcn}, and RGB models with a temporal head~\cite{hong2022spotting, xarles2024tdeed, liu2025f3set}. Hybrid approaches such as UMEG-Net~\cite{umegnet} distill pose and object keypoints into RGB representations. Skeleton pipelines require an upstream pose estimator, sensitive to occlusions and motion blur, and pure skeletons discard non-human cues such as the ball or the court. \textsc{SpotCap} therefore relies on visual signals only.  

\subsection{Sports video captioning and foundation models} Early tennis work paired dense event annotations with descriptions~\cite{faulkner2017tenniset}. In soccer, SoccerNet-Caption~\cite{mkhallati2023soccernetcaption} anchors commentaries to timestamps with a detect-then-describe baseline, and MatchTime~\cite{rao2024matchtime} shows the importance of video--text alignment. Sports foundation models such as UniSoccer~\cite{rao2025unisoccer} and SoccerMaster~\cite{yang2026soccermaster} train shared encoders on multiple tasks, and TimeSoccer~\cite{you2025timesoccer} predicts commentary timestamps and captions within a single MLLM, but at a coarse temporal resolution and without frame-level event spotting.  

In tennis, TennisExpert~\cite{liu2026tennisexpert} introduces TennisVL, 40,523 broadcast rallies with commentaries generated by Gemini~3~Pro from commentator transcripts, Match Charting Project shot records and score context. Its pipeline serializes the outputs of an event spotter and a scoreboard parser into a textual prompt $M_t$ for a separate Video-LLM, which prevents end-to-end optimization and discards fine-grained visual cues. Its event metadata are predictions of this spotter rather than human labels. We discuss their use for evaluation in Sec.~\ref{sec:dataset}. Concurrently, TennisVAR~\cite{mei2026tennisvar} addresses evidence-grounded tactical question answering on F$^3$Set rallies with its TRACE benchmark, but also relies on a cascaded design in which a separate event parser feeds a serialized event table to the LLM, and it does not generate rally-level commentary.

%% file: sec/3_SpotCap.tex
\section{SpotCap}

\textsc{SpotCap} follows the standard Video-LLM design: a visual backbone, an adapter mapping frame features into the embedding space of the LLM, and an autoregressive language decoder. Jointly spotting events and captioning rallies requires three changes to this design. First, each frame is compressed into a single visual token, so that dense sampling remains tractable. Second, visual tokens attend to each other bidirectionally, so that each frame can use both past and future context. Third, spotting losses supervise each visual token directly, alongside the captioning loss.

Scoreboard information, in contrast, can be read by a lightweight parser, so we keep it outside the model and provide it in the prompt: game state, players and server, complemented by short- and long-term memory following TennisExpert~\cite{liu2026tennisexpert}. The model can thus devote its capacity to visual dynamics and commentary generation.

\subsection{Visual encoding}

Unlike generalist video-LLMs, which sample clips sparsely, \textsc{SpotCap} ingests up to 2,200 frames per rally to preserve the temporal resolution needed for spotting. To keep this tractable and to align each frame with one position in the sequence, every frame is compressed into exactly one visual token, whose final hidden state in the LLM is fed to the spotting heads. The visual backbone is DINOv2-ViT-S/14~\cite{oquab2023dinov2}.

The adapter refines the 256 patch tokens (of dimension 384) of each $224{\times}224$ frame through four transformer blocks (self-attention and FFN) whose residual branches are zero-initialized, so that the stack starts as an identity mapping and progressively specializes. Then, an \emph{attention pooling} layer, in which a single learnable query attends to the refined tokens through one cross-attention layer, condenses each frame into a single 2,560-dimensional embedding. Finally, a two-layer \emph{projection MLP} aligns this vector with the embedding space of the language model.

\subsection{Text decoder}

For the language decoder, we build upon Qwen3-4B \cite{qwen2024qwen25} with a customized attention mechanism. Standard auto-regressive decoders strictly enforce causal masking across all positions, ensuring each token attends only to prior context. While most video-LLMs retain this causal structure to avoid disrupting the pre-trained weights, it hinders fine-grained temporal localization (Sec.~\ref{sec:ablation}): precise event boundaries often span only two to three adjacent frames, where future visual context is critical to resolve ambiguity and pinpoint the exact event moment. 

Inspired by prefix-LM paradigms \cite{beyer2024paligemma} and recent bidirectional video LLMs \cite{pmlr-v306-he26c}, we modify the attention mask into a hybrid formulation: visual tokens attend to one another bidirectionally via non-causal attention, while text prompt and caption tokens retain standard causal masking. 
Finally, we anchor the rotary position indices of visual tokens to elapsed time rather than frame rank: the $i$-th frame of a clip recorded at $f$~fps receives the (real-valued) position $p_i = 25\,i/f$, so that one position unit always corresponds to $1/25$\,s. This keeps temporal
distances consistent across TennisVL clips, whose native frame rate ranges from 25 to 59.94~fps.

\subsection{Scoreboard understanding}

In broadcast tennis videos, on-screen scoreboards provide critical context for coherent commentary. TennisVL obtains its scoreboard metadata from a large proprietary model (Gemini-3-flash) guided by hand-crafted prompts~\cite{liu2026tennisexpert}. We show that a much lighter pipeline suffices: a lightweight segmentation model detects the scoreboard, a fine-tuned Qwen3-VL-2B~\cite{bai2025qwen3vl} reads the cropped region, and deterministic score-transition rules recover both static metadata (\eg, player identities, server) and dynamic match state (\eg, score trajectory, point outcomes). It matches the displayed score, player names and server on 98.5\% of test rallies, so we use the dataset metadata as its proxy in rally-level experiments. Over a full match, the per-second reads are decoded globally by dynamic programming over stable reading plateaus, which makes the score trajectory robust to isolated misreads (Sec.~\ref{sec:fullmatch}).

Adapted from the prompting taxonomy of
TennisExpert~\cite{liu2026tennisexpert}, we define four conditioning
tiers, none of which exposes rally-level event ground truth at inference
time:

\begin{enumerate}
  \item \textbf{$V_t$:} minimal instruction prompt,
  \textit{``professionally commentate this tennis point.''}
  \item \textbf{$R_t$:} point-level scoreboard context (players, server,
  current score and point situation, \eg, game or set point), taken from
  the match metadata as a proxy for a real-time scoreboard parser,
  together with the point winner predicted by \textsc{SpotCap}
  (Sec.~\ref{sec:inference}).
  \item \textbf{$S_t$:} $R_t$ enriched with the generated commentaries of
  the last four points, kept in a first-in-first-out buffer.
  \item \textbf{$L_t$:} $S_t$ plus cumulative match statistics computed
  since the start of the match from the events predicted by the spotting
  heads: aces, double faults, first-serve percentage, return points won,
  winners and unforced errors, for each player.
\end{enumerate}

The score in $R_t$ is the one displayed before the point, so that no
tier reveals the point outcome. $S_t$ and $L_t$ are built exclusively
from \textsc{SpotCap}'s own predictions on previous points (generated
commentaries and spotted events), never from ground truth, except in the
oracle study of Table~\ref{tab:oracle}.

\subsection{Training objectives}

We apply the spotting losses of F$^3$Set~\cite{liu2025f3set} to the hidden state of each visual token. The training objective combines three terms:
\begin{itemize}
\item $\mathcal{L}_{\text{coarse}}$: a class-weighted cross-entropy loss computed over a linear classification head, with two classes, background and event, applied to the final hidden state of each visual token, predicting frame-level event presence. Ground-truth labels are assigned a hard binary target: a frame is labeled \textit{event} if it falls within $\pm 2$ frames of an annotated event, and \textit{background} otherwise.
\item $\mathcal{L}_{\text{group}}$: fine-grained attribute classification supervised only on frames labeled \textit{event} by the same $\pm 2$-frame rule as $\mathcal{L}_{\text{coarse}}$. For each mutually exclusive axis of the F$^3$Set~\cite{liu2025f3set} taxonomy (\textit{side}, \textit{court}, \textit{type}, \textit{direction}, \textit{result}, \textit{hand} and \textit{technique}), a dedicated linear classification head is trained using standard cross-entropy loss. 
\item $\mathcal{L}_{\text{cap}}$: the standard cross-entropy loss for autoregressive caption generation conditioned on the prefix tokens.
\end{itemize}

\vspace{1ex}

The overall training objective is a weighted combination of these losses:
\begin{equation}
    \mathcal{L}_{\text{total}} = \lambda_{\text{coarse}} \mathcal{L}_{\text{coarse}} + \lambda_{\text{group}} \mathcal{L}_{\text{group}} + \lambda_{\text{cap}} \mathcal{L}_{\text{cap}}.
\end{equation}

\subsection{Inference} 
\label{sec:inference}  
Visual tokens precede the text prompt and attend only to each other, so their hidden states do not depend on the prompt. A first pass over the visual tokens therefore yields all spotting predictions. Events are extracted from the coarse head by keeping local maxima of the event probability above $\tau=0.5$ within a $\pm 2$-frame window, and their attributes are read from the group heads. The point winner is derived from these predictions: the side (near/far) of the first detected event (the serve) is matched against the known server identity to anchor each side to a player, and the winner is inferred from the side and result attribute (\textit{winner} vs.\ \textit{error}) of the last detected event. This winner is inserted into $R_t$, the prompt is appended to the cached visual keys and values, and the caption is decoded autoregressively, so the visual tokens are encoded only once. In all rally-level experiments, the winner comes from this rule only, so that it reflects \textsc{SpotCap} alone.

\begin{table}[b!]
\centering
\caption{Computational efficiency at inference. VRAM and latency for TennisExpert cover only its Video-LLM and exclude the external PES model that produces $M_t$, so its full pipeline cost is higher. Token counts are per-rally averages.}
\label{tab:computational_efficiency}
\resizebox{\columnwidth}{!}{%
\begin{tabular}{llccc}
\toprule
\textbf{Model} & \textbf{Input} & \textbf{Input Tokens} & \textbf{VRAM (GB)} & \textbf{Latency (s)} \\
\midrule
Generalist video-LLM & Full raw video up to $t$ & $\mathcal{O}(T)$ & OOM & High \\
TennisExpert & $V_t + M_t + S_t + L_t$ & $\mathcal{O}(1)$ ($\sim$14k) & $\sim$20 & $<$ 2 \\
\textsc{SpotCap} &  $V_t + R_t + S_t + L_t$ & $\mathcal{O}(1)$ ($\sim$1k) & $\sim$11 & $\sim$2 \\
\bottomrule
\end{tabular}%
}
\end{table}

For full-match inference, with the same weights, the coarse head is run over a raw broadcast in 512-frame windows with a stride of 256. Frames whose event probability exceeds 0.99 are grouped into clusters (gaps of at most 150 frames), each padded into a rally segment (60 frames before, 75 after). A segment's end is extended to any chained peak above 0.9 within 150 frames, capped before the next segment, so that a final shot detected with lower confidence is not cut off. The higher threshold limits false detections between points. Each segment is then processed as above. The winner is read from the scoreboard when a score change is detected within the segment, and from the spotting rule otherwise.

%% file: sec/4_Experiment.tex
\section{Experiments}
\label{sec:experiments}
 
We evaluate \textsc{SpotCap} on TennisVL, currently the only benchmark pairing fine-grained event annotations with rally-level commentaries, and
ablate pre-training, bidirectional visual attention, the spotting loss and each conditioning tier.

\begin{table*}[b!]
\centering
\caption{Comparison of \textsc{SpotCap} with open-weight, proprietary and specialized models on TennisVL rally captioning. All results except \textsc{SpotCap} are reported from TennisExpert.}
\label{tab:main_comparison}
\small
\setlength{\tabcolsep}{4.2pt}
\renewcommand{\arraystretch}{1.15}
\begin{adjustbox}{max width=0.63\textwidth}
\begin{tabular}{lcccccccccc}
\toprule
\multirow{2}{*}{\textbf{Model}} & \multicolumn{4}{c}{\textbf{Traditional Metrics}} & \multicolumn{6}{c}{\textbf{LLM-based Metrics}} \\
\cmidrule(lr){2-5}\cmidrule(lr){6-11}
& BLEU-4 & METEOR & ROUGE-L & CIDEr & Acc & Coh & Exc & Pro & Pac & Total \\
\midrule
\multicolumn{11}{l}{\textit{Open-Weight Models (Zero-Shot)}} \\
InternVL3.5-8B   & 0.75 & 20.20 & 13.61 & 0.08 & 0.90 &  5.10 &  6.69 & 2.86 &  3.47 & 19.02 \\
InternVL3.5-38B  & 0.84 & 20.58 & 13.22 & 0.11 & 1.45 &  8.98 & 10.56 & 4.16 &  5.25 & 30.40 \\
Qwen3-VL-8B      & 1.20 & 18.90 & 14.90 & 3.89 & 1.70 & 10.56 & 11.78 & 5.05 &  8.59 & 37.68 \\
Qwen3-VL-32B     & 1.24 & 20.42 & 15.46 & 2.61 & 2.19 & 10.74 & 10.81 & 5.50 &  8.74 & 37.97 \\
Qwen3.5-35B      & 1.19 & 19.66 & 14.61 & 3.70 & 3.32 & 14.11 & 10.95 & 7.18 &  9.12 & 44.67 \\
\midrule
\multicolumn{11}{l}{\textit{Proprietary Models (Zero-Shot)}} \\
Claude-4.5-sonnet & 1.22 & 19.99 & 14.20 & 2.09  & 3.06 & 15.76 & 12.90 & 9.19  &  9.84 & 50.75 \\
Qwen3.5-plus      & 1.51 & 21.74 & 16.61 & 5.44  & 2.70 & 15.21 & 14.01 & 9.49  & 11.14 & 52.55 \\
Gemini-3-flash    & 1.57 & 19.11 & 16.02 & 7.31  & 5.31 & 13.11 & 13.08 & 10.19 & 10.81 & 52.50 \\
GPT-5.2           & 1.32 & 18.39 & 15.95 & 7.52  & 3.73 & 16.02 & 14.26 & 10.82 & 11.76 & 56.59 \\
Gemini-3-pro      & 1.78 & 20.02 & 17.41 & 10.11 & 3.96 & 16.50 & 14.54 & 11.63 & 13.25 & 59.89 \\
\midrule
\multicolumn{11}{l}{\textit{Specialized Models (Finetuned)}} \\
TennisExpert     & \textbf{7.98} & 31.54 & \textbf{29.16} & 43.71 & \textbf{15.79} & \textbf{19.29} & \textbf{16.84} & \textbf{16.73} & \textbf{19.40} & \textbf{88.05} \\
\textbf{\textsc{SpotCap} (Ours)} & 7.86 & \textbf{32.05} & 28.71 & \textbf{43.89} & 14.89 & 19.10 & 16.75 & 16.59 & 19.30 & 86.63 \\\bottomrule
\end{tabular}
\end{adjustbox}
\end{table*}
\subsection{Dataset}
\label{sec:dataset}
 
 TennisVL~\cite{liu2026tennisexpert} comprises 40,523 rallies from 202 professional matches (7.68\,s on average), split at the match level into 182 training matches (35,687 rallies) and 20 test matches (4,836 rallies). Each rally is paired with a commentary of 31.42 words on average, generated by Gemini~3~Pro from commentator transcripts, Match Charting Project (MCP)~\cite{mcp} shot records and score context. Event annotations follow F$^3$Set~\cite{liu2025f3set}: each event is defined by its hit frame and seven attributes (side, court, type, direction, result, hand, technique).
 
The event metadata released with TennisVL are predictions of the TennisExpert PES model. Since this model was trained on F$^3$Set rallies that partly overlap TennisVL, these labels are not independent ground truth for evaluating spotting. We therefore build alternative annotations with the following priority, applied per rally:

 (1) human F$^3$Set labels when the rally belongs to F$^3$Set (9.4\% of test rallies), (2) MCP shot labels timed by an audio hit detector, when the number of detected hits matches the number of charted shots (23.0\%), (3) PES timestamps with MCP labels, when the PES and MCP shot counts agree (56.1\%), (4) PES metadata otherwise (11.4\%). Only rules (1)--(2) are independent of the PES. On the training set, rule (2) covers 17.5\% of rallies, so training still relies largely on PES timestamps.
 
The audio hit detector localizes racket impacts in the broadcast soundtrack. Broadcast audio is often out of sync with the video (median offset of 2.75 frames, above two frames for 83\% of matches), so we apply one constant offset per match, fitted on the PES timestamps (F$^3$Set labels where available). Individual shot times thus remain independent of the PES. On F$^3$Set rallies that pass the count check (93.5\%), the detector reaches an F1 of 95.3 at ±2 frames.

\subsection{Training strategy}
\label{sec:training}
 
We train \textsc{SpotCap} in two stages on the corrected events and the TennisVL captions.
 
During the first stage, we extract sliding windows of 256 frames and convert their event annotations into synthetic question-answer pairs. For each window, one question is sampled among seven categories covering event presence (\textit{``Is there a serve in this clip?''}), shot count, serving side, rally outcome, and the description of individual or ordered shots (\textit{``Describe the last shot of this clip.''} $\rightarrow$ \textit{``a backhand winner cross-court''}). We train the visual backbone with a reduced learning rate, together with the adapter, the LoRA weights~\cite{hu2022lora} and the spotting heads, for 5 epochs of 24k windows. The spotting losses are applied in this stage as well, so variants fine-tuned without them keep the spotting heads learned in Stage~1.
 
In the second stage, we freeze the visual backbone and the adapter, and train the LoRA weights and the spotting heads on the full objective for 6 epochs. Training rallies are truncated to 500 frames to fit in the memory of a single GPU (about 5\% of rallies). Test rallies are processed in full. During training, the point winner in Rt and the memory (St, Lt) are taken from ground truth. Variants without pre-training skip Stage~1 and train the adapter from random initialization jointly with the LoRA weights and heads, the backbone remaining frozen.
 
 We use LoRA rank 256 ($\alpha=512$) and learning rates of $10^{-4}$ for the LoRA weights, MLP and heads, $5\times10^{-5}$ for the adapter and $10^{-5}$ for the visual backbone, with gradient accumulation over 16 steps. We set $\lambda_\text{coarse}=1$ throughout, with $\lambda_\text{group}=1$ and $\lambda_\text{cap}=1$ in the first stage, and $\lambda_\text{group}=0.2$ and $\lambda_\text{cap}=3$ in the second. The event class is weighted by 5 in $\mathcal{L}_\text{coarse}$. All models are trained on a single RTX 4090. Captions are decoded with beam search (beam size 5, length penalty 1.15).

\begin{table*}[t!]
\centering
\begin{minipage}[t]{0.65\textwidth}
\vspace{0pt}
\centering
\captionof{table}{Ablation study comparing TennisExpert and
\textsc{SpotCap} across input representations, memory conditioning and event spotting supervision. Spotting scores are computed on the full test set and only compared across \textsc{SpotCap} variants (comparison with the PES in Table~\ref{tab:spot_comparison}). Each row is a separately trained model. C: CIDEr, M: METEOR, R: ROUGE-L, B: BLEU-4.}
\label{tab:Input_ablation}
\scriptsize
\setlength{\tabcolsep}{3.3pt}
\renewcommand{\arraystretch}{1.10}
\resizebox{\linewidth}{!}{%
\begin{tabular}{lll|ccc|cccc|cccccc}
\toprule
\multirow{2}{*}{\textbf{Input}} & \multirow{2}{*}{\textbf{Memory}} & \multirow{2}{*}{\textbf{Spot Loss}}
& \multicolumn{3}{c|}{\textbf{Spotting}}
& \multicolumn{4}{c|}{\textbf{Captioning}}
& \multicolumn{6}{c}{\textbf{LLM-based Metrics}} \\
\cmidrule(lr){4-6}\cmidrule(lr){7-10}\cmidrule(lr){11-16}
& & & Edit & F1$_{\text{det}}$ & Win. Acc.
& C & M & R & B
& Acc & Coh & Exc & Pro & Pac & Total \\
\midrule
\multicolumn{16}{l}{\textit{Zero-Shot (Qwen3-VL-8B)}} \\
$V_t$       & -- & $\times$ & -- & -- & -- & 3.89 & 18.90 & 14.90 & 1.20 & 1.70 & 10.56 & 11.78 & 5.05  & 8.59  & 37.68 \\
$V_t + M_t$ & -- & $\times$ & -- & -- & -- & 4.40 & 21.17 & 16.39 & 1.58 & 7.86 & 14.62 & 14.10 & 11.20 & 13.75 & 61.53 \\
\midrule
\multicolumn{16}{l}{\textit{TennisExpert - Fine-Tuned (Qwen3-VL-8B)}} \\
$V_t$       & --          & $\times$ & -- & -- & -- & 7.86  & 16.30 & 16.15 & 1.95 & 4.10  & 15.05 & 6.63  & 6.49  & 10.46 & 42.74 \\
$V_t + M_t$ & --          & $\times$ & -- & -- & -- & 24.15 & 25.61 & 23.80 & 4.27 & 10.84 & 17.07 & 15.14 & 12.46 & 18.23 & 73.74 \\
$V_t + M_t$ & $S_t$       & $\times$ & -- & -- & -- & 41.92 & 31.54 & \textbf{29.24} & 7.88 & 15.49 & 18.75 & \textbf{16.92} & 15.63 & 19.17 & 85.97 \\
$V_t + M_t$ & $S_t + L_t$ & $\times$ & -- & -- & -- & 43.71 & 31.54 & 29.16 & \textbf{7.98} & \textbf{15.79} & \textbf{19.29} & 16.84 & \textbf{16.73} & \textbf{19.40} & \textbf{88.05} \\
\midrule
\multicolumn{16}{l}{\textit{\textsc{SpotCap}-4B - Fine-Tuned (Without Pre-Training, causal visual attention)}} \\
$V_t$       & -- & $\checkmark$ & 33.18 & 86.5 & 66.95 & 15.98 & 21.58 & 20.09 & 3.43 & -- & -- & -- & -- & -- & -- \\
\midrule
\multicolumn{16}{l}{\textit{\textsc{SpotCap}-4B - Fine-Tuned (Without Pre-Training)}} \\
$V_t$       & -- & $\times$     & --    & --   & --    & 7.83  & 17.66 & 18.00 & 2.44 & 3.3  & 14.1 & 10.0 & 7.4  & 14.3 & 49.2 \\
$V_t$       & -- & $\checkmark$ & 71.01 & 94.8 & 78.32 & 18.05 & 22.70 & 21.27 & 4.01 & 4.4  & 14.8 & 12.4 & 9.8  & 16.4 & 57.9 \\
$V_t + R_t$ & -- & $\checkmark$ & 71.14 & 94.7 & 78.32 & 31.12 & 28.37 & 24.70 & 5.61 & 11.8 & 18.6 & 16.2 & 15.3 & 18.7 & 80.5 \\
\midrule
\multicolumn{16}{l}{\textit{\textsc{SpotCap}-4B - Pre-Training only (Stage 1)}} \\
$V_t$       & -- & $\checkmark$ & \textbf{79.54} & \textbf{96.2} & \textbf{85.26} & 1.17  & 7.90  & 12.10 & 0.90 & -- & -- & -- & -- & -- & -- \\
\midrule
\multicolumn{16}{l}{\textit{\textsc{SpotCap}-4B - Fine-Tuned (With Pre-Training)}} \\
$V_t$       & --          & $\times$     & 76.47 & 95.7 & 81.55 & 17.78 & 22.60 & 21.58 & 4.10 & 4.7  & 14.8 & 12.7 & 9.7  & 16.5 & 58.5 \\
$V_t$       & --          & $\checkmark$ & 77.90 & 95.7 & 83.05 & 20.79 & 25.42 & 22.93 & 5.14 & 4.2  & 14.9 & 13.0 & 10.6 & 16.6 & 59.3 \\
$V_t + R_t$ & --          & $\checkmark$ & 78.51 & 96.1 & 84.48 & 42.69 & 31.56 & 28.34 & 7.79 & 14.85 & 19.09 & 16.63 & 16.40 & 19.25 & 86.21 \\
$V_t + R_t$ & $S_t$       & $\checkmark$ & 78.40 & 96.1 & 84.11 & \textbf{44.29} & 31.82 & 28.58 & 7.84 & 14.62 & 19.10 & 16.64 & 16.48 & 19.24 & 86.08 \\
$V_t + R_t$ & $S_t + L_t$ & $\checkmark$ & 78.86 & 96.1 & 83.92 & 43.89 & \textbf{32.05} & 28.71 & 7.86 & 14.89 & 19.10 & 16.75 & 16.59 & 19.30 & 86.63 \\
\bottomrule
\end{tabular}}
\end{minipage}\hfill
\begin{minipage}[t]{0.30\textwidth}
\vspace{0pt}
\centering
\captionof{table}{Spotting vs.\ the TennisExpert PES on Audio-MCP (1,113
rallies) and F$^3$Set (456 rallies, seen by the PES during
training), see Sec.~\ref{sec:metrics}.}
\label{tab:spot_comparison}
\scriptsize
\setlength{\tabcolsep}{2.5pt}
\resizebox{\linewidth}{!}{%
\begin{tabular}{llcccc}
\toprule
Subset & Model & Edit & F1$_{\text{det}}$ & F1$_{\text{evt}}$ & Win. \\
\midrule
\multirow{2}{*}{Audio-MCP} & TE PES & \textbf{78.36} & \textbf{95.02} & \textbf{45.73} & \textbf{80.97} \\
                           & Ours   & 77.38 & 94.22 & 38.33 & 79.27 \\
\midrule
\multirow{2}{*}{F$^3$Set}  & TE PES & \textbf{88.11} & 90.54 & \textbf{59.13} & \textbf{90.73} \\
                           & Ours   & 82.36 & \textbf{97.43} & 54.53 & 86.97 \\
\bottomrule
\end{tabular}}
\vspace{4mm}
 
\captionof{table}{Effect of prediction errors on \textsc{SpotCap}
captioning ($V_t{+}R_t{+}S_t{+}L_t$): predicted context vs.\ oracle
point winner and oracle memory.}
\label{tab:oracle}
\scriptsize
\setlength{\tabcolsep}{3pt}
\resizebox{\linewidth}{!}{%
\begin{tabular}{lcccc}
\toprule
Context & C & M & R & B \\
\midrule
Predicted       & 43.89 & 32.05 & 28.71 & 7.86 \\
Oracle winner   & 49.48 & 33.48 & 30.40 & 8.72 \\
+ oracle memory & \textbf{60.53} & \textbf{35.21} & \textbf{31.40} & \textbf{9.94} \\
\bottomrule
\end{tabular}}
\end{minipage}
\end{table*}

\subsection{Evaluation protocol}
\label{sec:metrics}
 
 Following F$^3$Set~\cite{liu2025f3set}, the Edit score is a normalized Levenshtein similarity between predicted and ground-truth event sequences, after removing background frames and merging consecutive duplicates. It measures whether the right events are detected in the right order, regardless of timing. F1$_{\text{det}}$ is the F1 score of event detection within $\pm2$ frames, regardless of attributes, and F1$_{\text{evt}}$ is the official F$^3$Set metric, which also requires correct attributes, within $\pm1$ frame. Edit is averaged over rallies and F1 scores are computed over all events. We also report the accuracy of the predicted point winner (Sec.~\ref{sec:inference}), which conditions $R_t$, $S_t$ and $L_t$.  
 
Since 67.5\% of test timestamps still derive from the PES (rules 3--4), spotting scores on the full test set favor TennisExpert and are only used to compare \textsc{SpotCap} variants (Table~\ref{tab:Input_ablation}). We compare \textsc{SpotCap} with the TennisExpert PES on two subsets whose labels do not come from it: \textit{Audio-MCP} (1,113 rallies, rule 2), whose Edit score is unbiased but whose timing slightly favors the PES through the per-match audio offset, and \textit{F$^3$Set} (456 rallies, rule 1), with human labels but about 80\% of rallies seen by the PES during training.
 
We report BLEU-4~\cite{papineni2002bleu},
METEOR~\cite{banerjee2005meteor}, ROUGE-L~\cite{lin2004rouge} and
CIDEr~\cite{vedantam2015cider} on the full test set, whose reference commentaries do not depend on the PES. Following
TennisExpert~\cite{liu2026tennisexpert}, we also report an LLM-based score: a judge (Gemini-3-flash) grades each commentary on 0--100 across five dimensions of 20 points each: factual accuracy, narrative coherence, excitement, tactical professionalism and pacing.

\subsection{Main results}
\label{sec:results}
 
Table~\ref{tab:main_comparison} compares \textsc{SpotCap} with zero-shot models and with TennisExpert. As observed in~\cite{liu2026tennisexpert}, zero-shot models lack domain grounding: none exceeds a CIDEr of 10.11 or an LLM score of 59.89, and scaling model size brings inconsistent gains. \textsc{SpotCap} performs on par with TennisExpert, with slightly higher CIDEr and METEOR but slightly lower BLEU-4, ROUGE-L and LLM score (86.63 vs.\ 88.05). This parity is obtained with a much lighter design: TennisExpert cascades a dedicated spotter and an 8B Video-LLM that reads the spotted events serialized as text ($M_t$), whereas \textsc{SpotCap} performs both tasks within a single 4.2B model, reducing the input context from $\sim$14k to $\sim$1k tokens and the memory from $\sim$20 to $\sim$11\,GB (Table~\ref{tab:computational_efficiency}).
 
Table~\ref{tab:spot_comparison} compares \textsc{SpotCap} with the
dedicated TennisExpert PES on the two independent subsets, both of which favor the PES. On Audio-MCP, \textsc{SpotCap} stays within two points of it in Edit score, F1$_\text{det}$ and winner accuracy, while the PES remains ahead in F1$_\text{evt}$ (45.73 vs.\ 38.33). On F3Set, where the PES was trained on about 80\% of the rallies, results are mixed: SPOTCAP obtains a higher F1det (97.43 vs. 90.54), while the PES is ahead in ordering, attributes and winner accuracy. Given this overlap, we report this subset for completeness and do not draw conclusions from it.

\begin{figure*}[t]
  \centering
  \includegraphics[width=0.8\textwidth]{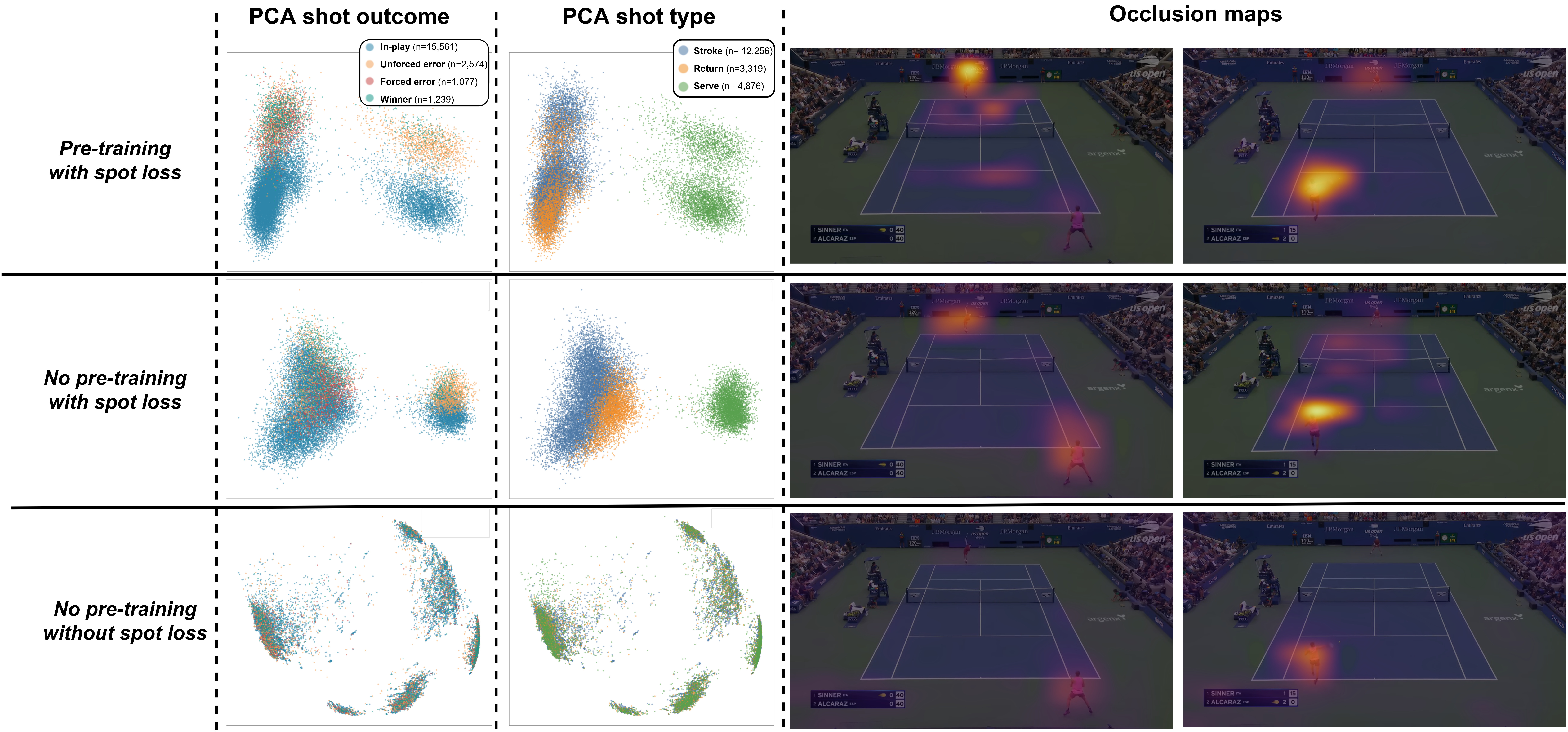}
  \caption{Effect of pre-training and spotting loss on visual   representations. Rows: model variants. (Left) PCA of last-layer hidden   states of visual tokens at annotated test events, colored by shot outcome and shot type. These two components explain 15.4\%, 17.2\% and 70.6\% of the variance (top to bottom). Without spotting loss, representations collapse onto a few dominant directions. (Right) Occlusion sensitivity maps: spotting loss and pre-training shift sensitivity from the players toward the net and the court regions related to the ball trajectory.}
  \label{fig:pca}
\end{figure*}

\subsection{Ablation study}
\label{sec:ablation}
 
 Table~\ref{tab:Input_ablation} analyzes bidirectional visual attention, the spotting loss, pre-training and each conditioning tier.   Without pre-training, replacing the hybrid mask with causal attention over visual tokens drops the Edit score from 71.01 to 33.18 and degrades all captioning metrics (\eg, CIDEr from 18.05 to 15.98). Causal attention prevents each frame from seeing the following ones, which are often needed to localize and classify a fleeting event.   
 
 Adding the spotting loss improves captioning (\eg, CIDEr from 17.78 to 20.79 with pre-training): frame-level supervision helps caption generation rather than competing with it. Stage 1 pre-training, which combines Q\&A supervision with visual backbone fine-tuning, further improves both tasks, raising the Edit score from 71.01 to 77.90 with video input only. After Stage~1 alone, \textsc{SpotCap} already reaches an Edit score of 79.54, although it cannot yet generate commentary. Across fine-tuned configurations with pre-training, the Edit score stays between 76.5 and 78.9: additional context does not degrade spotting. Each configuration is trained separately, so spotting scores vary slightly across tiers although, for given weights, spotting does not depend on the prompt. With video input only ($V_t$), \textsc{SpotCap} outperforms TennisExpert on all lexical metrics and approaches TennisExpert with $V_t+M_t$, although the latter reads the events predicted by its external spotter. With $V_t+R_t$, \textsc{SpotCap} outperforms TennisExpert with $V_t+M_t$ on all metrics (86.21 vs.\ 73.74 LLM score), although $R_t$ only contains the score context and the predicted winner, whereas $M_t$ also encodes the spotted shots and their attributes. This suggests that a textual serialization of spotted events is not required when the decoder has direct access to dense visual tokens, although the two systems also differ in backbone and prompt content.
 
Memory tiers substantially improve TennisExpert but bring only marginal gains to \textsc{SpotCap}, which therefore remains slightly below TennisExpert on the LLM score. As memory is built from predictions, errors propagate across points, and Table~\ref{tab:oracle} shows that \textsc{SpotCap} is sensitive to them: the ground-truth point winner raises CIDEr from 43.89 to 49.48, and ground-truth memory further to 60.53. In full-match inference, score changes read on the scoreboard can supply the winner for many points, reducing this source of error. The limited capacity of a 4B decoder adapted with LoRA, which must process up to 2,200 visual tokens, spot events and generate commentary, may also limit its use of cross-point context. Larger decoders or full fine-tuning are natural directions (Sec.~\ref{subsec:Future}).
 
\subsection{Visual representation analysis}
\label{sec:representation}
  We project the last-layer hidden states of visual tokens at the 20,451 annotated test events onto their first two principal components, colored by shot type and by shot outcome (Fig.~\ref{fig:pca}). Without pre-training or spotting loss, the first two components explain 70.6\% of the variance, against 17.2\% with the spotting loss and 15.4\% with both: representations collapse onto a few dominant directions, and neither shot types nor outcomes are organized. Spotting supervision spreads the representations over more dimensions and separates serves from other shots, while strokes and returns remain entangled. With pre-training, serves form well-separated clusters, strokes and returns become partially distinguishable, and errors begin to separate from in-play shots. Frame-level supervision thus structures the visual token space around the event attributes that captioning relies on.
  
Occlusion sensitivity maps (Fig.~\ref{fig:pca}, right) show which image regions most affect the spotting predictions. Without pre-training or spotting loss, sensitivity is weak and mostly concentrated on the players. With spotting supervision, and more markedly with pre-training, it extends to regions relevant to the rally beyond the players, such as the net and the court zones toward which the ball is likely to travel. Spotting supervision and pre-training thus guide the model toward the contextual cues needed to interpret shot outcomes.

\subsection{Qualitative results}
\label{sec:qualitative}

\begin{figure*}[t]
  \centering
  \includegraphics[width=0.85\textwidth]{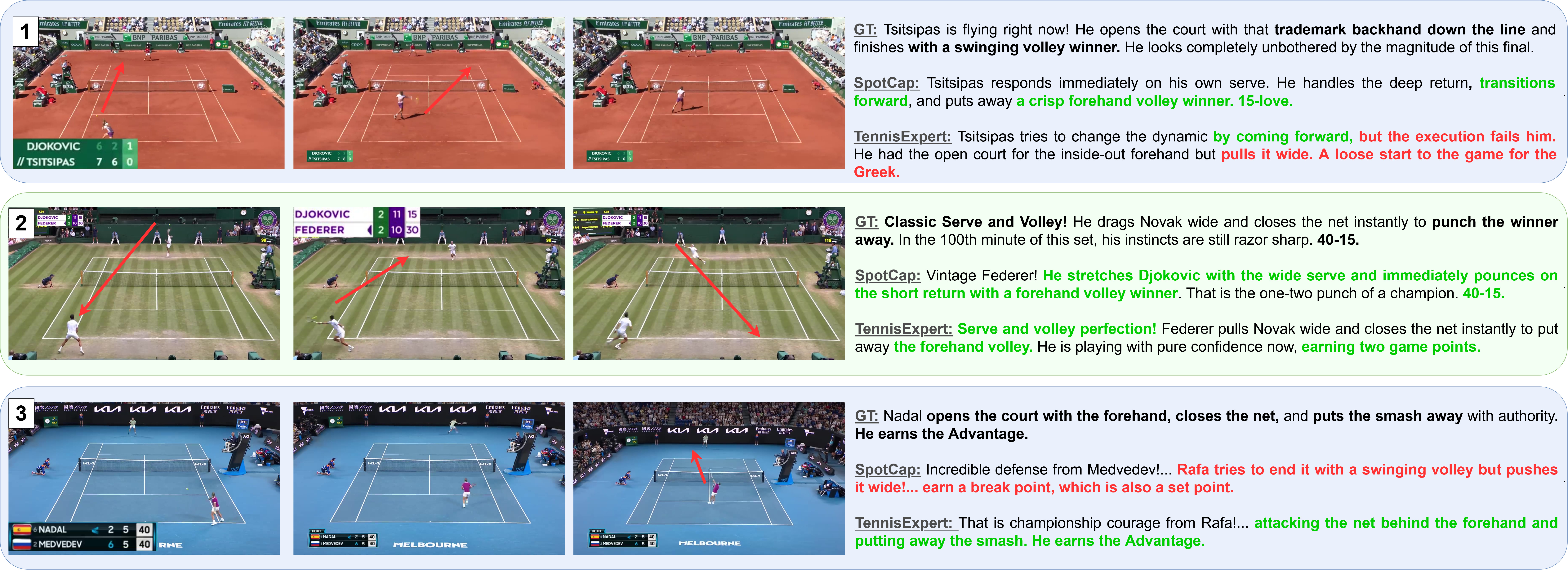}
  \caption{Qualitative examples on TennisVL test rallies, with three key
  frames per rally and the ball trajectory overlaid. Green marks facts
  consistent with the ground truth (GT) and red marks contradictions.
  (1)~TennisExpert reverses the point outcome. (2)~Both models are
  correct. (3)~Failure case: \textsc{SpotCap} reverses the point outcome
  and the resulting score.}
  \label{fig:qualitative}
\end{figure*}

Figure~\ref{fig:qualitative} shows three test rallies. In the first, \textsc{SpotCap} correctly describes the net approach and the volley winner, whereas TennisExpert reverses the point outcome. In the second, both models capture the serve-and-volley pattern and the resulting score. The third is a failure case: \textsc{SpotCap} reverses the point outcome and the resulting score, while TennisExpert describes the rally correctly. In both failure cases, a wrong point outcome leads the model to hallucinate shots that justify it, consistent with the impact of the point winner observed in Table~\ref{tab:oracle}.

\subsection{Full-match inference}
\label{sec:fullmatch}
We run segmentation and scoreboard tracking on three complete held-out finals and compare them with the TennisVL point clips (Table~\ref{tab:fullmatch}). TennisVL does not contain a clip for every point, so we selected, before evaluation, the three test matches with the fewest annotation gaps. Even these miss individual points, so a predicted segment without a matching clip is not necessarily an error. We therefore report \emph{recall}, the fraction of annotated points overlapped by a predicted segment, and \emph{clean} segmentation, the fraction of annotated points captured by a single segment that contains all of their shots and none from a neighboring point. One of the authors manually reviewed all 105 predicted segments without a matching clip. 100 predicted segments are real points missing from TennisVL and only 5 are false detections (3 of them replays), for a false-positive rate of 0.7\% (5/703 segments). Scoreboard tracking is evaluated independently of segmentation: the globally decoded state (sets, games, points) at the start of each clip agrees with the TennisVL scoreboard metadata on all 613 points, using multiple frames per plateau (a majority vote over the once-per-second OCR reads) so that a single frame with an occluded or misread scoreboard does not flip the decoded state.

\begin{table}[!ht]
\centering
\small
\setlength{\tabcolsep}{3pt}
\begin{tabular}{lccccc}
\toprule
Match & Pts & Recall & Clean & FP & State \\
\midrule
USO'21 Raducanu--Fernandez & 165 & 98.8 & 96.4 & 0.0 & 100 \\
AO'24 Sinner--Medvedev     & 339 & 97.1 & 95.6 & 1.1 & 100 \\
RG'24 Swiatek--Paolini     & 109 & 99.1 & 97.2 & 0.8 & 100 \\
\midrule
All                        & 613 & 97.9 & 96.1 & 0.7 & 100 \\
\bottomrule
\end{tabular}
\caption{Full-match segmentation and scoreboard tracking on three held-out finals (US Open, Australian Open, Roland-Garros), in \%. Pts: number of annotated points. Recall: fraction of annotated points overlapped by a predicted segment. Clean: fraction of annotated points captured by a single segment containing all of their shots and none from a neighboring point. FP: false-positive rate among predicted segments, verified manually. State: fraction of points whose pre-point score and server are both decoded correctly.}
\label{tab:fullmatch}
\end{table}

%% file: sec/5_ccl.tex
\section{Conclusion}
\label{sec:conclusion}

We introduced \textsc{SpotCap}, to the best of our knowledge the first single model that jointly performs frame-level event spotting, with fine-grained event attributes, and rally-level captioning from native high-frame-rate video. Its spotting heads can also segment raw broadcasts into rallies without
retraining, opening the way to full-match commentary without an external spotter. To evaluate spotting fairly, we also built test annotations independent of the TennisExpert spotter from human F$^3$Set labels and audio-timed MCP records. With a single 4.2B-parameter model trained on one RTX 4090, \textsc{SpotCap} is competitive with TennisExpert in captioning while using a 14$\times$ shorter input context and about half the inference memory. Our experiments show that: (i) without memory, SPOTCAP outperforms TennisExpert with a 14× shorter context and no serialized events, suggesting that such a serialization is not required, (ii) a pre-training stage using Q\&A pairs derived from spotting annotations improves both tasks, (iii) a single token per frame nearly matches the dedicated TennisExpert spotter in event detection on audio-annotated rallies, although it remains behind on fine-grained attributes, (iv) frame-level spotting supervision improves captioning and structures the visual token space by event category, and (v) bidirectional attention over visual tokens is essential for precise spotting, doubling the Edit score compared with causal attention.

\subsection{Limitations} 
\label{subsec:Limitations} 
Our corrected annotations remain partial: only 32.4\% of test rallies are labeled independently of the TennisExpert PES, and training still relies largely on its timestamps, which favors the PES in our comparisons and bounds the timing precision \textsc{SpotCap} can learn. Reference commentaries are generated by Gemini~3~Pro and the LLM-based score relies on a Gemini judge, which may favor Gemini-like phrasing. Scoreboard context is taken from the dataset metadata, which our lightweight parser matches on 98.5\% of test points, but its residual errors are not propagated. Memory is built from predictions, so prediction errors propagate into our results: oracle context raises CIDEr from 43.89 to 60.53 (Table~\ref{tab:oracle}), which may partly explain why memory benefits \textsc{SpotCap} less than TennisExpert. Point winner prediction reaches about 84\% accuracy, most errors arising from ambiguous final shots close to the lines, and a wrong winner can lead to hallucinated shots (Fig.~\ref{fig:qualitative}). In full-match inference, the scoreboard can supply it for many points. The comparison with TennisExpert also involves different backbones, and all results are obtained with a single seed. Finally, TennisVL only contains professional broadcast footage.

\subsection{Future work}
\label{subsec:Future}
A first direction is a cleaner and less synthetic benchmark built from Match Charting Project records, with human shot labels timed by audio and commentaries derived from human sources such as commentator transcripts rather than generated captions. As a first step, we will release our corrected annotations under the MCP license (CC BY-NC-SA 4.0). Acoustic cues, such as impact sounds and umpire calls, could also be given to the model to disambiguate uncertain events and the point winner, the main source of headroom (Table~\ref{tab:oracle}). Finally, a larger decoder or full-parameter fine-tuning should help exploit cross-point memory, and allocating one token per attribute axis rather than per frame, with an adapted temporal encoding, is another promising direction.